\documentclass[sigconf,nonacm]{acmart}

\setkeys{acmart.cls}{balance=false}
\makeatletter\let\tableinput\@@input\makeatother
\usepackage{colortbl}
\usepackage{tikz}
\usetikzlibrary{positioning,arrows.meta}
\definecolor{improve}{HTML}{155789}\definecolor{decline}{HTML}{A53940}
\definecolor{ocean}{HTML}{176C70}
\definecolor{ink}{HTML}{244359}

\usepackage{placeins}

\setcopyright{none}
\makeatletter\let\hyxmp@parse@acmart\relax\makeatother
\newcommand{\tracksuffix}{}
\newcommand{\insertclassification}{}
\AtBeginDocument{\hypersetup{pdfpublisher={},pdflicenseurl={},pdfcopyright={},pdfsubject={Geospatial forecasting and spatially adaptive computation}}}
\begin{document}
\title[Where Does More Computation Help?]{Where Does More Computation Help? Investigating Spatial Heterogeneity in Geospatial Forecasting with Looped Transformers\tracksuffix}
\author{Kaiqi Chen}
\email{chenkaiqi@csu.edu.cn}
\affiliation{\department{School of Geosciences and Info-Physics}\institution{Central South University}\city{Changsha}\country{China}}
\author{Min Deng}
\correspondingauthor
\email{dengmin@csu.edu.cn}
\affiliation{\department{School of Geosciences and Info-Physics}\institution{Central South University}\city{Changsha}\country{China}}
\renewcommand{\shortauthors}{Chen and Deng}
\begin{abstract}
Geospatial forecasting models increasingly account for spatial heterogeneity through location-specific representations, spatial dependencies, and model parameters, yet typically apply the same computational depth to all locations. Do different geographical locations benefit from different amounts of computation? Inspired by recent advances in large language models, we develop two looped Transformer architectures for geospatial forecasting, Mid-Loop and Tail-Loop, which repeatedly execute the middle and final spatial blocks, respectively. We evaluate both architectures under training from scratch and loop conversion on eight datasets. First, computational gains saturate rapidly, with 25 of 32 configurations reaching near-optimal overall forecasting accuracy by depth two at their primary horizons. The near-optimal band allows 0.2\% of depth-one mean absolute error (MAE) above the minimum. Second, the benefits of additional computation exhibit spatial heterogeneity, spatial clustering, and non-monotonic variations with forecast horizon. In New York taxi forecasting, the proportion of locations reaching computational saturation at depth four rises from 2.3\% at 30 minutes to 55.5\% at three hours and then falls to 3.8\% at six hours. Third, fixed location-specific depths improve MAE by at most 0.324\% across Native Tail-Loop models, but spatially adaptive depth allocation offers substantial potential for computational savings. At the same overall accuracy requirement, spatially adaptive depth allocation could reduce theoretical recurrent node updates relative to uniform depth in 15 of 32 configurations, including nearly 50\% in New York taxi forecasting at the 0.2\% error tolerance. These findings reveal a computational dimension of spatial heterogeneity and provide empirical guidance for developing spatially adaptive geospatial forecasting models.
\end{abstract}

\insertclassification
\begin{teaserfigure}
\centering\includegraphics[width=.91\textwidth]{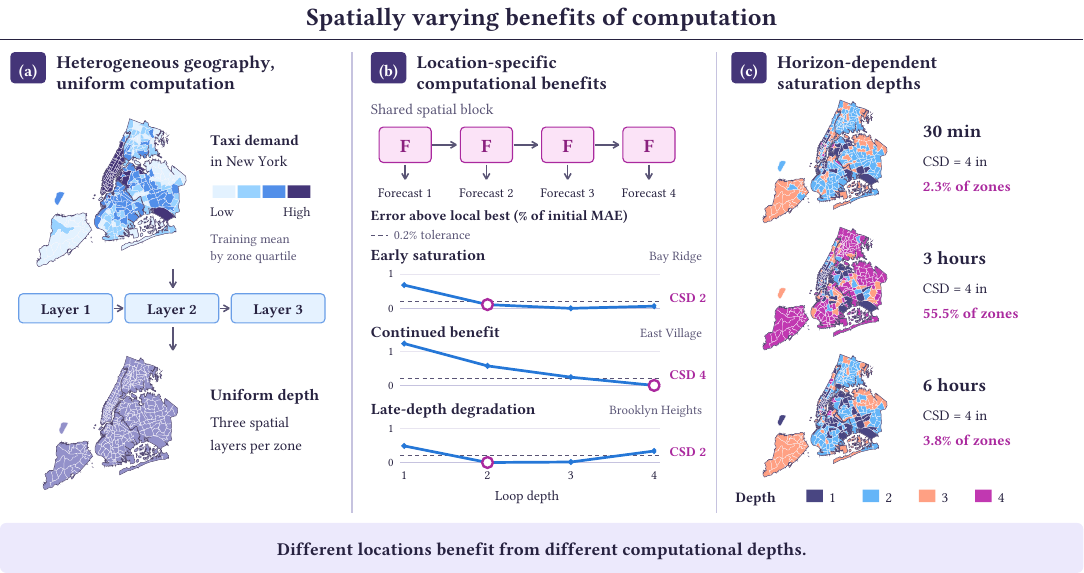}
\caption{Spatial differences in New York taxi forecasting. (a) All zones receive the same depth. (b) At one hour, Bay Ridge saturates early, East Village improves through depth four, and Brooklyn Heights reaches its minimum at depth two. The open circle marks the first depth within the dashed tolerance. (c) The share of zones saturating at depth four rises and falls with horizon. Panels (b,c) use Native Tail-Loop.}
\Description{A demand map and uniform three-layer model are followed by measured error curves for three zones. Three maps show 2.3, 55.5 and 3.8 percent of zones at saturation depth four at half an hour, three hours and six hours.}
\label{fig:overview}
\end{teaserfigure}
\maketitle
\hypersetup{pdfpublisher={},pdflicenseurl={},pdfcopyright={},pdfsubject={Geospatial forecasting and spatially adaptive computation}}
\section{Introduction}
Spatial heterogeneity is a fundamental characteristic of geographical systems and a major challenge in geospatial forecasting. Geospatial effects, including spatial dependence and spatial heterogeneity, play important roles in shaping the predictability of geographical processes~\cite{predictability}. For example, mean taxi demand varies substantially across the zones of New York City (Figure~\ref{fig:overview}a). Modern geospatial forecasting models accommodate such differences through location-specific representations, adaptive spatial dependencies, and location-specific parameters~\cite{stae,astgcn,agcrn}. Many of these models still employ a fixed computational depth for all locations~\cite{stae,dcrnn,agcrn}. These models can therefore adapt how information is processed at different locations, but not how much computation is performed at each location.

Do all geographical locations benefit equally from additional computation? Increasing computational depth may improve forecasts at some locations, have little effect at others, or even reduce forecasting accuracy. Moreover, the benefits of additional computation may vary with the forecast horizon, even for the same location. Such differences suggest that computational depth itself could be an important dimension of spatial heterogeneity. Investigating this dimension requires a forecasting architecture that can generate predictions at different computational depths.

Recent advances in large language models have highlighted computational depth as an important dimension of model capability. Conventional Transformers increase depth by stacking additional layers, typically introducing new parameters for each layer~\cite{vaswani}. In contrast, looped Transformers repeatedly execute a shared block, allowing effective computational depth to increase without a proportional increase in model parameters. Originally introduced in the Universal Transformer~\cite{ut}, recurrent-depth architectures have recently demonstrated their potential for scaling inference-time computation and improving reasoning performance~\cite{saunshi,huginn}. These developments provide a new opportunity for geospatial forecasting. By repeatedly executing a spatial attention block, a forecasting model can progressively refine its spatial representations and generate forecasts at successive loop depths. Each iteration receives the previous hidden state, so the same learned projections can give different weights to information from other locations. Figure~\ref{fig:overview}b illustrates three distinct responses to such computation at the same one-hour forecast horizon. Bay Ridge reaches near-optimal accuracy at depth two, East Village continues to benefit through depth four, and Brooklyn Heights exhibits increasing errors after depth two. For Bay Ridge, the small improvement after depth two stays within the near-optimal error band. In Brooklyn Heights, the fourth iteration moves the forecast outside that band. Although the same spatial block is repeatedly executed across all locations, its predictive benefits differ considerably among them. This observation motivates a systematic investigation of the geographical variation in the benefits of additional computation.

Introducing looped Transformers into geospatial forecasting raises several important scientific questions. First, forecasting future geographical processes relies on a finite history of observations. Additional computation may improve the utilization of available spatiotemporal information, but its benefits for forecasting accuracy may diminish as computational depth increases. Second, geographical processes exhibit both spatial heterogeneity and spatial dependence. Locations with different dynamics and spatial contexts may benefit from different computational depths, while neighboring locations may exhibit similar responses to additional computation. Furthermore, changes in the forecast horizon may alter these spatial patterns (Figure~\ref{fig:overview}c). Third, spatial differences in computational benefits create opportunities for allocating computational resources according to geographical locations. Understanding these differences is therefore important for characterizing spatial heterogeneity and improving the trade-off between forecasting accuracy and computational cost. These considerations motivate three research questions.

\begin{description}
\item[RQ1.] \textbf{Computational benefits.} How does increasing loop depth affect forecast accuracy, and when do accuracy gains diminish?
\item[RQ2.] \textbf{Spatial heterogeneity.} How do the benefits of additional computation vary across locations and forecast horizons, and what spatial patterns do they exhibit?
\item[RQ3.] \textbf{Spatially adaptive computation.} To what extent can location-specific loop depths improve the trade-off between forecast accuracy and computational cost?
\end{description}

We study eight datasets spanning traffic, urban mobility, air quality, temperature and streamflow. The main contributions of this study are threefold.
\begin{itemize}
\item \textbf{Looped Transformers for geospatial forecasting.} To the best of our knowledge, this is the first systematic empirical investigation of spatially heterogeneous computational benefits using looped Transformers for geospatial forecasting. Inspired by recent advances in large language models, we develop two spatial loop architectures, Mid-Loop and Tail-Loop, and investigate them under two complementary training strategies. Both architectures repeat a shared spatial attention block.
\item \textbf{Spatial heterogeneity in computational benefits.}\newline Through extensive experiments on eight geospatial forecasting datasets, we reveal the saturation of computational gains and their heterogeneous responses across locations and forecast horizons. We introduce optimal loop depth and computational saturation depth to characterize these responses and identify spatial clustering in two geographical case studies.
\item \textbf{Spatially adaptive computation.} We quantify the potential benefits of location-specific computational depths and demonstrate that spatially differentiated computation can substantially reduce theoretical recurrent node updates even when additional accuracy gains are limited. We further reveal how the spatial scale of accuracy requirements influences computational allocation.
\end{itemize}

\section{Related Work}
\subsection{Spatial Heterogeneity in Geospatial Forecasting}
Existing studies address spatial heterogeneity through location-specific representations, adaptive spatial dependencies, and location-specific parameters. STAEformer distinguishes locations through adaptive spatiotemporal embeddings~\cite{stae}. DCRNN propagates observations along directed roads~\cite{dcrnn}. ASTGCN learns which locations and times to attend to~\cite{astgcn}. AGCRN learns both the dependencies between road sensors and parameters specific to each node~\cite{agcrn}. These approaches adapt the information available to a forecast. We hold the geographical support fixed and measure the change in local prediction error after each additional loop iteration.

\subsection{Computational Depth and Looped Transformers}
The Universal Transformer shares a learned transformation across successive steps~\cite{ut}. Recurrent-depth language models use additional inference steps to refine predictions with shared weights~\cite{huginn}. Recent studies investigate the saturation of computational gains and the relationship between shared and independent layers~\cite{parcae,isodepth}. Other studies explore the conversion of pretrained Transformers into looped architectures through gated progressive updates~\cite{glm} or loop-aware residual connections~\cite{loopres}. Recurrent depth has also been studied in numerical prediction. Dudley and Oymak~\cite{dudley} compare looping, depth and latent computation on time-series and tabular tasks. Lai et al.~\cite{lai} study repeated computation for predicting unseen dynamical systems. Mu2ReST uses recursive prediction across spatial resolutions for long-term forecasting~\cite{mu2rest}. We hold the spatial resolution and forecast horizon fixed while varying the number of executions of a shared spatial block. The same trained forecaster produces a depth--error curve for each location and horizon.

\subsection{Adaptive Computation}
Existing adaptive computation methods learn when or where computation should stop. The Universal Transformer allows different sequence elements to halt at different steps~\cite{ut}, and AP-GCN learns a propagation depth for each graph node~\cite{apgcn}. Forecasting systems can also vary inference effort by generating and scoring candidate futures~\cite{ttc}. Our study complements these approaches by measuring the geographical variation in computational benefits and quantifying the update counts attainable by assigning depths locally. Using the full set of measured errors gives a reference accuracy and update count against which a learned policy can be evaluated.

\section{Looped Transformers for Geospatial Forecasting}
We construct two looped Transformers that differ in where recurrent computation acts on a geospatial forecast. We train each architecture from scratch and by loop conversion, so that the effect of loop placement can be examined under either training strategy. Forecasts from successive loop depths then allow us to measure the accuracy gain from another spatial iteration, trace how that gain varies across locations and horizons, and evaluate how many updates different spatial allocations require.

\subsection{Looped Transformer Architectures}
\label{sec:architecture}
\begin{figure*}[t]
\centering\includegraphics[width=.98\textwidth]{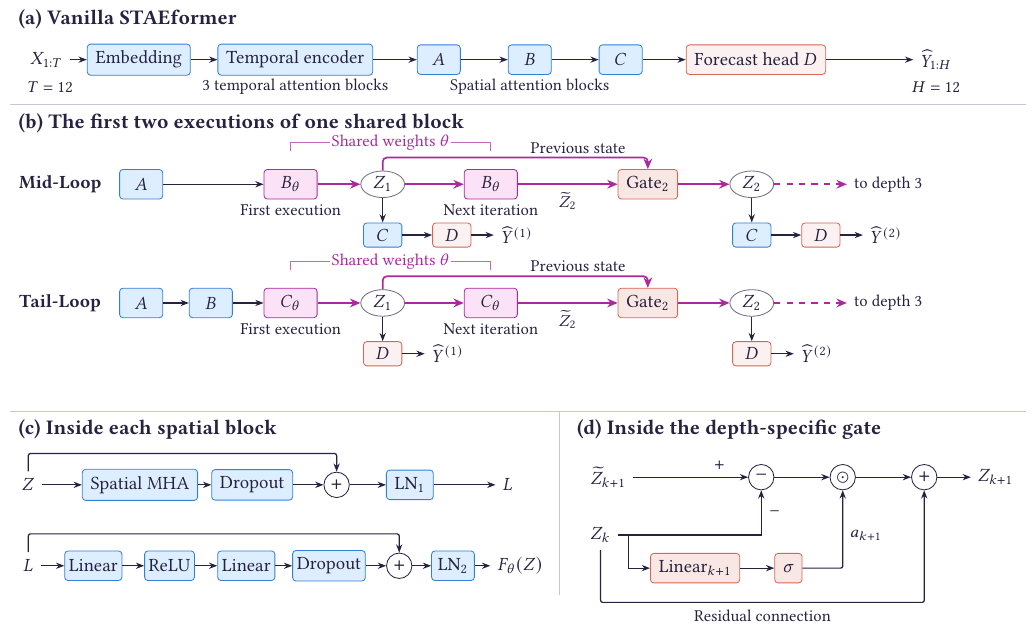}
\caption{Spatial computation in the forecasting backbone and its looped variants. (a) The temporal encoder has three blocks. The spatial blocks $A,B,C$ have the same structure and distinct weights. (b) Reading from left to right, the first two executions of $B_\theta$ or $C_\theta$ use the same parameters within each row. Forecasts at different depths use the same prediction head, with an additional shared readout through block $C$ in Mid-Loop. Later depths repeat the second step with a depth-specific gate. All exits predict the same twelve future horizons. (c) Spatial multihead attention projects $Q,K,V$ from the same state, attends across locations, concatenates the four heads and projects the output. (d) The scalar gate weights the candidate minus the previous state before residual addition.}
\Description{An unrolled diagram shows Z1 feeding the shared block and Gate 2. Gate 2 combines Z1 with the second proposal to produce Z2. Both states use the same forecast head on the branch through C and D in Mid-Loop or directly through D in Tail-Loop. Only the updated state continues to the next execution.}
\label{fig:architecture}
\end{figure*}

STAEformer~\cite{stae} separates temporal attention from spatial attention. This separation lets us vary the depth of spatial processing while retaining the input embeddings, temporal blocks and forecast head. The backbone takes 12 historical observations at each of $N$ locations. Here a location is the unit for which a forecast is issued, such as a traffic sensor, monitoring station, grid cell, taxi zone or river gauge. The embeddings combine the observed value, calendar information and a learned representation for each location and input step. Three temporal blocks process this history. Three distinct spatial blocks $A,B,C$ then exchange information across locations, and a readout $D$ predicts the next 12 observations (Figure~\ref{fig:architecture}a). 

\paragraph{Spatial attention block.}
The temporal encoder supplies a tensor $Z\in\mathbb R^{T\times N\times d}$, with $T$ input times, $N$ locations and $d$ features. For each time $t$, a head projects the $N$ rows of $Z_t$ into queries $Q$, keys $K$ and values $V$ using learned affine maps $Q=Z_tW_Q+b_Q$, $K=Z_tW_K+b_K$ and $V=Z_tW_V+b_V$. Following scaled dot-product attention~\cite{vaswani}, its attention weights and output are
\begin{equation}
 \mathbf P=\operatorname{softmax}_{\rm row}(QK^\top/\sqrt{d_h}),\qquad U=\mathbf P V ,
 \label{eq:attention}
\end{equation}
where $d_h$ is the head width. Row $i$ of $\mathbf P\in\mathbb R^{N\times N}$ gives the weights used to combine information from all locations for location $i$. The output projection gives $M(Z_t)=[U_1|\cdots|U_4]W_O+b_O$. Each spatial block then computes
\begin{align}
 L&=\operatorname{LN}_1(Z+\operatorname{drop}(M(Z))),\notag\\
 F_\theta(Z)&=\operatorname{LN}_2(L+\operatorname{drop}(\operatorname{FFN}(L))).\label{eq:block}
\end{align}
The feed-forward network computes $\operatorname{FFN}(L)=\operatorname{ReLU}(LW_1+b_1)W_2+b_2$ (Figure~\ref{fig:architecture}c). The three blocks have this structure and distinct parameters. Although the parameters of the recurrent spatial block are shared across loop depths, the input representations change after each iteration, allowing the spatial attention weights and the resulting information aggregation to vary across depths. Global attention already connects all locations on the first execution.

The two architectures place recurrent computation at different stages of spatial processing (Figure~\ref{fig:architecture}b). Mid-Loop repeats $B$ on an intermediate representation. Its state is passed to $C$ and then $D$ whenever a forecast is read. Tail-Loop repeats $C$ immediately before $D$, so the updated representation directly determines the forecast. We define the \emph{loop depth} $k$ as the total number of executions of the shared spatial block, including its initial execution. A single forecast at depth $k$ therefore requires $k+2$ spatial block executions in either architecture. 

\paragraph{Gated recurrent spatial computation.}
Inspired by the gated progressive updates introduced in recent looped language models~\cite{glm}, we incorporate a depth-specific gating mechanism into recurrent spatial computation. At each additional loop iteration, the shared spatial block generates a candidate representation. A learnable sigmoid gate then controls the relative contributions of the previous and candidate representations. The gate produces a scalar value for each location and input time step using parameters shared across locations and time steps but specific to each loop depth. Its value is broadcast across feature channels. The first execution is ungated and gives $Z_1=F_\theta(Z_0)$. From depth $k\geq1$ to $k+1$, the candidate, gate and fused state in Figure~\ref{fig:architecture}(b,d) are

\begin{align}
 \widetilde Z_{k+1}&=F_\theta(Z_k),\qquad a_{k+1}=\sigma(Z_kw_{k+1}+b_{k+1}),\notag\\
 Z_{k+1}&=(1-a_{k+1})\odot Z_k+a_{k+1}\odot\widetilde Z_{k+1}.\label{eq:gate}
\end{align}
To introduce recurrent computation gradually, the gate weights are initialized to zero and the biases to $-3$, yielding an initial gate value of approximately 0.047. This design allows additional spatial computation to refine the existing representations while retaining most of the initial representation at the beginning of training. The block executes at every requested depth.

Mid-Loop passes the current state through $C$ and then the forecast head $D$. Tail-Loop reads it directly with $D$. The depth-specific forecasts are 
\begin{equation}
 \widehat Y^{(k)}_{\mathrm{Mid}}=D(C(Z_k)),\qquad
 \widehat Y^{(k)}_{\mathrm{Tail}}=D(Z_k).\label{eq:readout}
\end{equation}
One forecast contains all $H=12$ horizons. Increasing $k$ changes the spatial processing applied to the same observations and targets. Increasing the forecast horizon changes which future observation is predicted. In Mid-Loop, reading several depths incurs an execution of $C$ at every requested depth. Its output never feeds back into $B$. 

\subsection{Training Strategies}
\emph{Training from scratch} optimizes each looped architecture end to end from random initialization. Within a dataset and seed, the looped models and the independently trained three-block Vanilla control start with the same values for their common parameters. \emph{Loop conversion} starts from the selected checkpoint of trained Vanilla. We turn its middle or final block into a shared recurrent block, initialize the depth-specific gates, and continue training the resulting model. A second copy of the checkpoint continues training as Vanilla. This control measures the improvement attainable from further training with the original architecture. 

Every forecast in Eq.~\eqref{eq:readout} contributes to training. With maximum loop depth $K_{\max}$ and standardized prediction residual $e^{(k)}$, the loss is
\begin{equation}
 \mathcal{L}=\frac{1}{K_{\max}}\sum_{k=1}^{K_{\max}}
   \operatorname{mean}_{\mathrm{valid}}\!\left( |e^{(k)}|+0.5(e^{(k)})^2 \right).
 \label{eq:loss}
\end{equation}
The mean covers observed targets across examples, locations and horizons. Joint supervision gives a single fitted model a forecast at each depth.

\subsection{Computational Depth Evaluation}
For a location $i$ and horizon $h$, let $R_{i,h}(k)$ denote mean absolute error (MAE) at loop depth $k$. We also evaluate root mean squared error (RMSE), which gives greater weight to large residuals. Holding $i,h$ fixed and writing $R_k=R_{i,h}(k)$, the absolute reduction $R_1-R_k$ is in the units of the target. For $R_1>0$, cumulative and marginal computational gains, in percent, are
\begin{equation}
 G_k=100\frac{R_1-R_k}{R_1},\qquad
 g_k=100\frac{R_{k-1}-R_k}{R_1}\quad(k\geq2\text{ for }g_k).\label{eq:gain}
\end{equation}
Positive values indicate lower error. To distinguish the exact minimum from a small late improvement, let $R_*=\min_{1\leq j\leq K_{\max}}R_j$ and define
\begin{align}
 k_{\rm opt}&=\min\{j:R_j=R_*\},\notag\\
 k_{\rm sat}&=\min\{j:R_j\leq R_*+\tau R_1\}.\label{eq:csd}
\end{align}
Optimal loop depth (OLD) first attains the minimum. Computational saturation depth (CSD) identifies the earliest loop depth that achieves near-optimal accuracy within the evaluated depth range. By definition, $k_{\rm sat}\leq k_{\rm opt}$ because the minimum lies inside the near-optimal band. The allowance $\tau=0.002$ is 0.2\% of MAE at depth one. In Figure~\ref{fig:overview}b, Bay Ridge already enters the allowance at depth two although its error falls further at depth three. Forecasting accuracy may still change at greater depths.

\subsection{Spatial Heterogeneity Analysis}
To characterize the spatial heterogeneity of computational benefits, we examine four aspects---spatial variation, spatial clustering, spatial pattern stability, and their associations with geographical characteristics.

\paragraph{Spatial variation.}

To characterize the spatial heterogeneity of computational benefits, we examine both the loop depth at which each location achieves high forecasting accuracy and the magnitude of its accuracy improvement. For each location and forecast horizon, we calculate the MAE at every loop depth using all valid predictions across forecast origins and random seeds. Equation~\eqref{eq:csd} then provides the local OLD and CSD.

The best absolute and relative accuracy gains are defined as
\begin{gather*}
 G^{\mathrm{abs}}_{i,h}=R_{i,h}(1)-\min_k R_{i,h}(k),\\
 G^{\mathrm{rel}}_{i,h}=100\frac{G^{\mathrm{abs}}_{i,h}}{R_{i,h}(1)}
 \quad R_{i,h}(1)>0.
\end{gather*}

To identify where additional computation improves or worsens forecasts, we further calculate the signed gain at depth $k$,
\[
 G^{\mathrm{signed}}_{i,h}(k)=R_{i,h}(1)-R_{i,h}(k).
\]
Positive and negative values indicate improvements and deteriorations in forecasting accuracy, respectively. Figure~\ref{fig:cluster}(d,h) maps this gain at depth four.

Regional MAE is calculated as
\[
 R_h(k)=\sum_i w_i R_{i,h}(k),\qquad w_i=\frac{n_{i,h}}{\sum_j n_{j,h}},
\]
where $w_i$ is the proportion of valid prediction targets contributed by location $i$ at horizon $h$, and $n_{i,h}$ is its valid target count across origins and seeds. By combining local gains with these weights, we can determine how improvements and deteriorations at different locations affect overall forecasting accuracy.
\[
 R_h(1)-R_h(k)=\sum_i w_i G^{\mathrm{signed}}_{i,h}(k).
\]

\paragraph{Spatial clustering.}

To examine whether computational saturation depths exhibit spatial clustering, we measure the proportion of neighboring locations with identical CSD values. Following the join-count approach to spatial autocorrelation~\cite{clifford}, we define
\begin{equation}
 S_h=\frac{1}{|E|}\sum_{(i,j)\in E}\mathbf{1}\{k^{\rm sat}_{i,h}=k^{\rm sat}_{j,h}\},
 \label{eq:joins}
\end{equation}
where $E$ is the set of undirected neighboring location pairs.

Since identical depths may occur frequently simply because one depth dominates the study region, we compare the observed agreement with that expected under random spatial distributions of the same depth labels,
\[
 S_h^{\rm random}=\frac{\sum_j n_j(n_j-1)}{N(N-1)}.
\]
Here, $n_j$ is the number of locations with saturation depth $j$, and $N$ is the total number of eligible locations.

We perform 999 random permutations of the depth labels on the fixed spatial graph and define excess neighborhood agreement as
\[
 100\bigl(S_h-\overline S_h^{\rm perm}\bigr)\quad\text{percentage points},
\]
where $\overline S_h^{\rm perm}$ is the mean agreement across the permutations. Larger positive values indicate stronger spatial clustering beyond random expectations. Values near zero indicate little excess clustering, while negative values indicate that locations with different saturation depths tend to be adjacent. A one-sided permutation test is used to assess the statistical significance of spatial clustering.

\paragraph{Spatial pattern stability.}

To examine the stability of computational saturation depths, we construct CSD maps from models trained with different random seeds and from different evaluation periods. We assess stability from two perspectives---whether spatial clustering remains evident and whether individual locations retain the same saturation depth. The first is evaluated using the excess neighborhood agreement introduced above. The second is measured by the proportion of locations with identical CSD values between two maps,
\begin{equation}
 A_{a,b}=\frac{1}{N}\sum_i\mathbf{1}\{k_i^{(a)}=k_i^{(b)}\}.\label{eq:mapmatch}
\end{equation}
Here, $k_i^{(a)}$ and $k_i^{(b)}$ denote the saturation depths of location $i$ in maps $a$ and $b$. Higher values indicate greater consistency in location-specific saturation depths. We compare five independently trained Native Tail-Loop models and three chronological evaluation periods in each geographical case.

\paragraph{Geographical associations.}

To investigate which geographical characteristics are associated with spatial differences in computational benefits, we calculate Spearman rank correlations~\cite{spearman} between location attributes and local computational measures. The attributes describe geographical characteristics, temporal dynamics, and spatial relationships, while the computational measures include CSD, absolute gain, relative gain, and signed gain. Examples include land fraction and mean taxi demand, temporal variability and lag correlation, and correlation with neighbors. Persistence MAE and depth-one MAE describe forecasting difficulty.

For a geographical characteristic $x$ and a computational measure $y$, Spearman's rank correlation is defined as
\begin{equation}
 \rho_s(x,y)=\operatorname{Corr}\!\left(\operatorname{rank}(x),\operatorname{rank}(y)\right).
 \label{eq:spearman}
\end{equation}
The coefficient ranges from $-1$ to $+1$. Positive and negative values indicate positive and negative monotonic associations, respectively, while larger absolute values indicate stronger associations. The geographical attributes are described in Appendix~\ref{sec:moran}.

\subsection{Accuracy--Computation Trade-off Analysis}
To investigate the potential benefits of spatially adaptive computation, we examine two complementary objectives---improving forecasting accuracy and reducing computational cost. The first evaluates the maximum accuracy improvement achievable by assigning the best fixed loop depth to each location. The second investigates how computational requirements can be reduced while maintaining a specified level of overall forecasting accuracy.

\paragraph{Potential accuracy improvement.}

At a fixed horizon, we compare the lowest MAE attainable with one uniform depth and with a fixed OLD for each location,
\[
 R^*_{\rm uniform}=\min_k R_h(k),\qquad
 R^*_{\rm local}=\sum_i w_i\min_k R_{i,h}(k).
\] The difference between these two errors represents the maximum accuracy improvement attainable by assigning a fixed, location-specific depth to each location using the evaluated forecasts. As a percentage of the best uniform MAE, this gain is\[G_{\rm local}^{\max}=100\frac{R^*_{\rm uniform}-R^*_{\rm local}}{R^*_{\rm uniform}}.\]

\paragraph{Potential computational savings.}
Different locations benefit differently from additional computation. By allocating more computation to locations with greater predictive benefits, we may achieve the required overall forecasting accuracy with less computation. We measure recurrent spatial computation by the total number of theoretical recurrent node updates,
\[
\mathcal C(\mathbf{k})=\sum_{i=1}^{N}k_i,
\]
where $k_i$ is the loop depth assigned to location $i$, including the initial execution of the shared spatial block. Each execution at one location counts as one update.

To compare different allocation strategies under the same accuracy requirement, we define the maximum allowable regional MAE as
\[
B_h=R_{\mathrm{uniform}}^*+\tau R_h(1),
\]
using the same error tolerance as in Eq.~\eqref{eq:csd}. Uniform allocation applies the same depth to all locations. Independent local allocation assigns each location its own CSD. Joint allocation chooses the depths together to meet the regional accuracy requirement.

Consider three equally weighted locations, whose MAEs decrease from 1.004, 3.020, and 1.004 at depth one to 1.000, 3.000, and 1.000 at depth two, respectively. Uniform and independent local allocation both assign depth two to all three locations, requiring six recurrent node updates. Joint allocation assigns depth two only to the second location, which benefits most from additional computation. This allocation achieves a regional MAE of 1.6693, satisfying the required error limit of approximately 1.6700 while reducing recurrent node updates from six to four.

More generally, joint depth allocation seeks to minimize recurrent computation while satisfying the overall forecasting accuracy requirement.
\begin{equation}
\begin{aligned}
\min_{\mathbf{k}}\quad
&\sum_{i=1}^{N}k_i\\
\text{s.t.}\quad
&\sum_{i=1}^{N}w_iR_{i,h}(k_i)\leq B_h,\\
&k_i\in\{1,\ldots,K_{\max}\}.
\end{aligned}
\label{eq:allocation}
\end{equation}
We solve this optimization problem using dynamic programming (Appendix~\ref{sec:allocation-details}).

Let $k_{\mathrm{uni}}$ denote the shallowest uniform depth satisfying the same accuracy requirement. Its cost is $\mathcal C_{\mathrm{uniform}}=Nk_{\mathrm{uni}}$. The computational savings of a depth allocation strategy are calculated as
\[
S_{\mathrm{comp}}
=
100\left(
1-\frac{\mathcal C(\mathbf{k})}
{Nk_{\mathrm{uni}}}
\right).
\]
Positive values indicate computational savings, zero indicates the same cost, and negative values indicate increased computational requirements. In the three-location example, the saving is $100(1-4/6)=33.3\%$. Table~\ref{tab:cost} reports measured dense inference latency. Using the measured test errors at successive loop depths, this analysis estimates the potential savings in recurrent spatial computation for a specified forecast horizon.
\par

\section{Experimental Settings}

We evaluate four loop configurations on each of eight forecasting tasks. All eight enter the regional accuracy and allocation comparisons. Two geographical case studies compare spatial clustering on a regular grid (ERA5) and an irregular partition (New York taxi zones).

\subsection{Datasets}\label{sec:v9data}
\begin{table*}[!t]
\caption{Eight forecasting tasks differ in both spatial support and the physical duration of a forecast step. Every task uses 12 past observations to predict the next 12. Counts refer to forecast origins.}
\label{tab:data}\centering\small
\begin{tabular*}{\textwidth}{@{\extracolsep{\fill}}llllrrrrrr@{}}\toprule
Domain & Dataset & Target & Spatial support & Step & Primary lead & Train & Validation & Calibration & Test\\\midrule
\tableinput tables/tasks.tex
\bottomrule\end{tabular*}\end{table*}

Table~\ref{tab:data} distinguishes traffic speed on two California road networks~\cite{dcrnn} from traffic flow in PeMS districts 04 and 08~\cite{astgcn}. We aggregate January--December 2023 New York yellow taxi pickups by TLC zone~\cite{tlc}. London observations are hourly PM$_{10}$ concentrations~\cite{london,bayesnf}. The ERA5 subset of WeatherBench 2~\cite{wb2} covers a $15\times15$ grid in East Asia ($105$--$126^\circ$E, $22.5$--$43.5^\circ$N) from 2015 to 2022. The CAMELS-US subset comprises 69 gauges in hydrologic region 02 with at least 95\% historical coverage, from 1980 to 2014~\cite{camels,addor}. For the geographical case studies, we join ERA5 cells that share a side and New York zones that share a boundary of positive length. The TLC zone polygons and LocationID lookup were retrieved on December 4, 2026. The ancillary source manifest identifies the geometry by checksum. 

\paragraph{Observed targets and calendar splits.}
We keep the targets and evaluation origins identical across depths at any given horizon. Target scaling uses only the training interval. London, ERA5 and CAMELS use 70/10/20 chronological target-time splits. The first 70\% of the middle interval is reserved for checkpoint selection and the remaining 30\% for exit calibration. Other tasks retain the benchmark windows and divide the middle interval by date. All 12 targets must fall inside their designated period. Measured zeros are retained for taxis and streamflow. Roads retain the benchmark masks. The New York windows exclude the daylight-saving transition, and negative London PM$_{10}$ is missing. In London, ERA5 and CAMELS, inputs carry the last valid value forward and start at zero before the first observation. All evaluation uses observed targets. 

\begin{table*}[!tp]\centering\fontsize{7.8}{8.25}\selectfont
\caption{Forecasting performance of looped Transformers across datasets and forecast horizons. Calibration selects the depth for each seed and horizon. Values are five-seed means. Each entry gives MAE / RMSE above its differences from same-strategy Vanilla. Signed $\varepsilon$ denotes a nonzero difference smaller than 0.0005 in magnitude. Blue (negative) and red (positive) denote error reductions and increases. Bold marks the lowest unrounded error within a training strategy. A dagger marks the primary horizon, and an asterisk indicates a primary-horizon MAE improvement after adjustment for 32 comparisons. Target units are provided in Table~\ref{tab:data}.}
\label{tab:horizon-scores}
\setlength{\tabcolsep}{3pt}\renewcommand{\arraystretch}{.97}
\newcommand{\scorepair}[2]{\makebox[27.5pt][r]{#1}\hspace{3pt}/\hspace{.3pt}\makebox[27.5pt][r]{#2}}
\newcommand{\deltapair}[2]{{\fontsize{6.7}{7}\selectfont\scorepair{#1}{#2}}}
\begin{tabular}{@{}ll*{6}{c}@{}}\toprule
&&\multicolumn{3}{c}{Training from scratch}&\multicolumn{3}{c}{Loop conversion}\\
\cmidrule(lr){3-5}\cmidrule(l){6-8}
Dataset&Lead&Vanilla&Tail-Loop&Mid-Loop&Vanilla&Tail-Loop&Mid-Loop\\\midrule
\tableinput tables/performance.tex
\bottomrule\end{tabular}\end{table*}

\begin{figure*}[!tp]\centering\includegraphics[width=.98\textwidth]{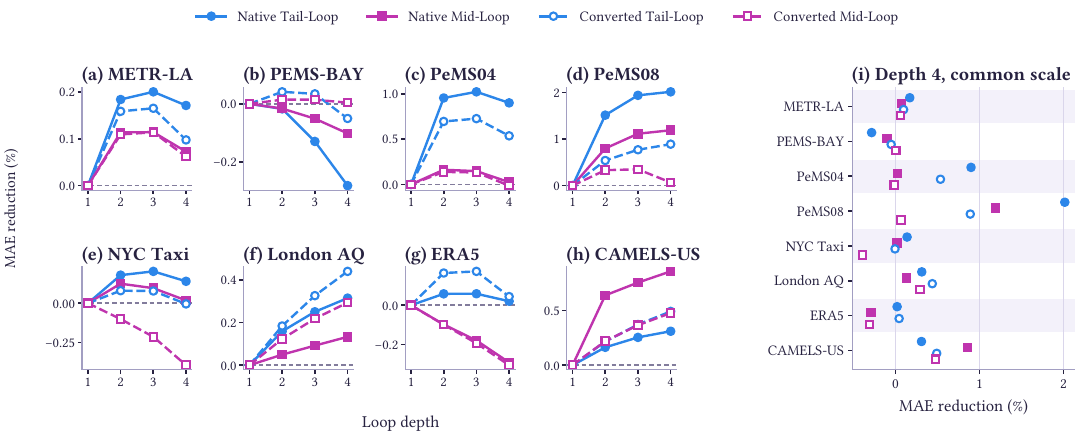}
\caption{Primary-horizon MAE reduction as the shared block is repeated. Panels (a--h) use task-specific scales to show curve shape. Panel (i) compares depth four on one common scale. Positive values indicate lower error than at depth one of the same fit.}\Description{Eight panels trace the four model configurations. The common scale shows the largest positive gains on PeMS08.}\label{fig:gains}\end{figure*}

\subsection{Experimental Configurations}
Each task crosses two loop placements with two training strategies at maximum depth four. We label models trained from scratch \emph{native} and models obtained by loop conversion \emph{converted}. Two Vanilla controls and five seeds (42--46) bring the total to 240 primary fits. Independent depth-eight models on London and CAMELS add 40 fits. Ten untied six-block controls on PeMS08 and ERA5 compare parameter counts and errors at the same executed depth. We also compare looped and Vanilla models at approximately the same training cost on those two tasks.

\subsection{Implementation and Evaluation Protocol}
Table~\ref{tab:hyper} gives the shared backbone configuration. Adam starts at $10^{-3}$ for training from scratch and $3\times10^{-4}$ for loop conversion, with effective batch size 16. A five-epoch plateau halves the rate down to $10^{-6}$. Training from scratch uses a minimum of 20 epochs, patience 20 and cap 100. The corresponding values for conversion are 15, 15 and 80.

For each seed, the checkpoint minimizes joint validation loss. Calibration MAE selects one uniform exit per horizon, breaking ties toward smaller depths. We score both test MAE and test RMSE at that exit (Table~\ref{tab:horizon-scores}). For model performance comparisons, the forecasting errors are averaged across five random seeds after selecting the loop depth on the calibration data. For spatial depth analysis and computational allocation, we aggregate prediction errors across seeds and forecast origins at each fixed loop depth.

\paragraph{Uncertainty and stability.}
For model differences we resample paired seeds and contiguous seven-day blocks using the same draws for both models (2,000 replicates). For the family of 32 primary-lead, calibration-selected MAE comparisons against same-route Vanilla, a sensitivity analysis uses 32,768 replicates and two-sided Bonferroni percentile intervals. We also adjust the eight main spatial permutation tests together. These tests concern labels conditional on a fit. To examine variation from fitting and from time, we rebuild maps separately for five seeds and three chronological groups of test days. Day groups are disjoint in forecast origins and lie within the previously used test period. The shorter London and PeMS test periods contain few seven-day blocks. 

\section{Experimental Results}

\subsection{Forecasting Performance}

Table~\ref{tab:horizon-scores} compares the forecasting performance of Vanilla, Mid-Loop, and Tail-Loop across different datasets, forecast horizons, and training strategies. The benefits of recurrent spatial computation vary considerably across forecasting tasks. On PeMS08, both native looped architectures consistently reduce MAE and RMSE across the three forecast horizons, whereas their counterparts on NYC Taxi generally provide no accuracy advantage over Vanilla. Moreover, the improvement on PeMS08 becomes larger at longer forecast horizons. For Native Mid-Loop, the PeMS08 MAE reduction grows from 1.27\% at 15 minutes to 2.88\% at one hour.

\begin{figure*}[!tp]\centering\includegraphics[width=.98\textwidth]{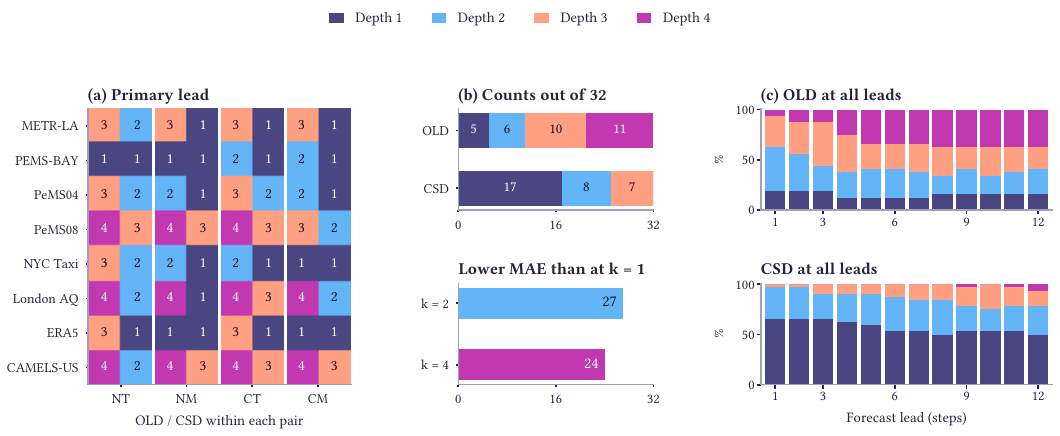}
\caption{Regional depth and accuracy across all four loop configurations. (a) Within each pair, the left cell is OLD and the right cell CSD. NT, NM, CT and CM denote native Tail, native Mid, converted Tail and converted Mid. (b) Counts at each dataset's primary horizon. (c) Bars give the share of 32 configurations at each depth by lead.}\Description{At the primary lead the OLD counts are 5, 6, 10 and 11. The CSD counts are 17, 8, 7 and zero. The horizon panels retain the separate distributions.}\label{fig:regional-depth}\end{figure*}
\begin{figure*}[!tp]\centering\includegraphics[width=.98\textwidth]{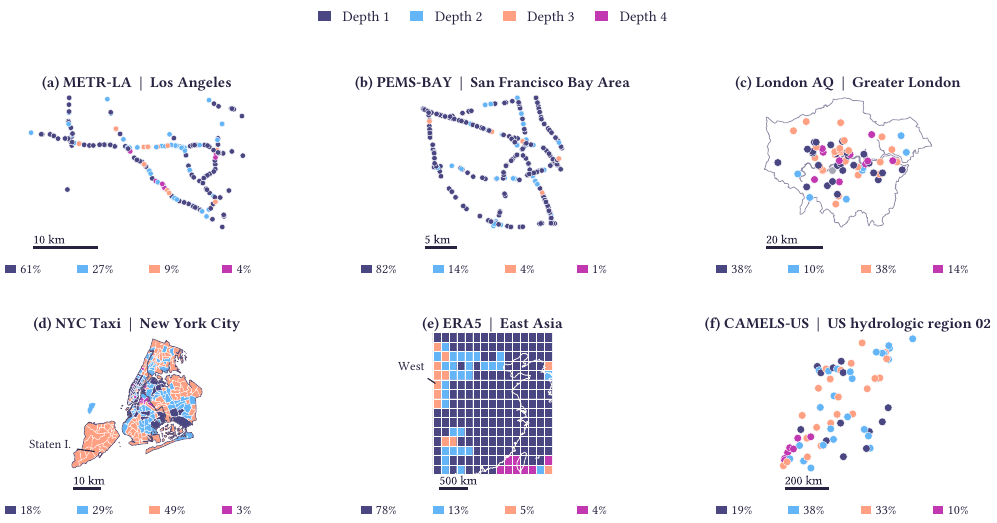}
\caption{Where do local forecasts first reach near-optimal accuracy? Native Tail-Loop CSD at the primary lead on six geographical supports. Percentages use eligible locations. Gray denotes missing labels. Panels (d,e) mark Staten Island and the western edge of the ERA5 grid. Figure~\ref{fig:topology} gives topology-only views for the two PeMS flow tasks.}\Description{Road sensors, monitors, zones, cells and gauges show different mixtures of saturation depths. Staten Island is mostly depth three. Large parts of the ERA5 interior are depth one.}\label{fig:atlas}\end{figure*}

The effectiveness of recurrent spatial computation also depends on loop placement and training strategy. On PeMS08, Mid-Loop performs better when trained from scratch, whereas Tail-Loop performs better after loop conversion. London AQ exhibits a similar dependence on training strategy. Overall, loop conversion improves MAE over its corresponding Vanilla baseline in 34 of 52 dataset--horizon comparisons, compared with 19 of 52 for training from scratch.

The accuracy advantage of looped Transformers is nevertheless task-dependent. After adjustment for multiple comparisons at the primary forecast horizons, only Converted Tail-Loop on PeMS08 achieves a statistically significant MAE reduction relative to Vanilla. These results motivate a closer examination of the benefits of increasing loop depth within individual forecasting models.

\subsection{Computational Benefits and Saturation}

Figure~\ref{fig:gains} reveals three distinct responses to increasing loop depth. Accuracy saturates rapidly, continues to improve, or declines. Most accuracy gains on METR-LA and PeMS04 occur at shallow depths. Several configurations on PeMS08, London AQ, and CAMELS-US continue to improve with deeper computation. In contrast, additional iterations increase forecasting errors in some configurations on PEMS-BAY and ERA5.

\begin{figure*}[!tp]\centering\includegraphics[width=.98\textwidth]{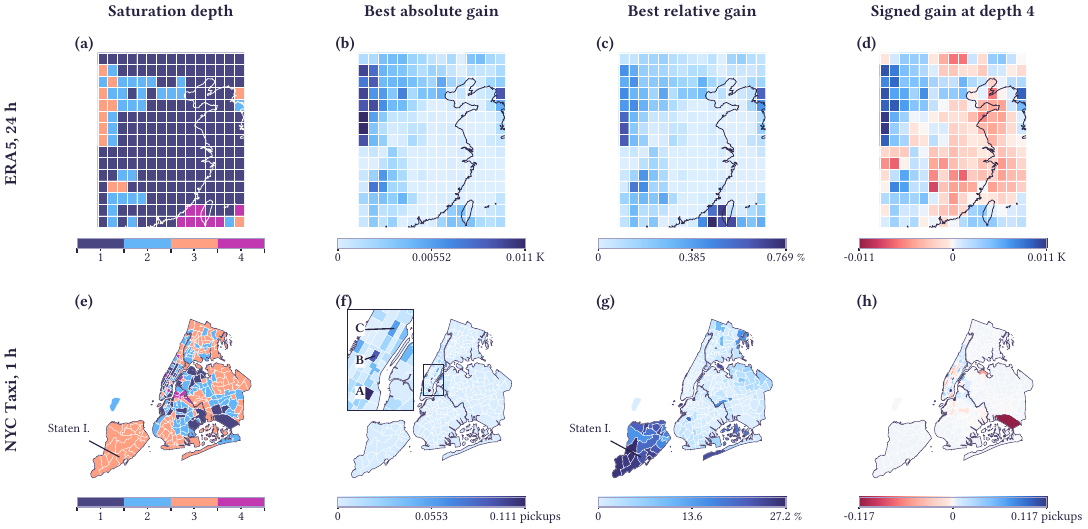}
\caption{Local saturation depth, best absolute and relative MAE gains, and signed gain at depth four. The inset in (f) locates East Village (A), Midtown Center (B) and Upper East Side North (C). Staten Island is marked in (e,g). Gain scales in (b,c,f,g) are linear. In (d,h), blue indicates lower error and red higher error.}\Description{Four aligned maps each for ERA5 and New York. Parts of the western grid improve while central areas worsen. Staten Island has high relative gains but small changes in pickup units.}\label{fig:cluster}\end{figure*}

The common-scale comparison in Figure~\ref{fig:gains}i highlights substantial differences in the magnitude of these benefits. PeMS08 achieves the largest relative MAE reduction at depth four, while most configurations on METR-LA, NYC Taxi, and ERA5 remain close to zero. Thus, both the direction and magnitude of computational benefits vary across forecasting tasks.

The distribution of regional saturation depths provides a quantitative summary of these patterns (Figure~\ref{fig:regional-depth}a,b). At the primary forecast horizons, 25 of the 32 configurations achieve near-optimal forecasting accuracy at a loop depth of two or less. Although 11 configurations achieve their lowest MAE at depth four, none requires depth four to reach near-optimal accuracy. Depths two and four improve on depth one in 27 and 24 configurations, respectively. Across all twelve lead indices, 24 to 31 of the 32 configurations reach saturation by depth two (panel c).

The experiments with a maximum loop depth of eight further demonstrate that computational saturation is task- and metric-dependent (Figure~\ref{fig:deep}). Within the separately trained depth-eight London AQ models, moving from depth four to eight continues to reduce both MAE and RMSE. On CAMELS-US, moving from depth four to eight reduces MAE but increases RMSE in all four configurations. These results indicate that increasing loop depth does not guarantee consistent improvements in forecasting accuracy.

\subsection{Spatial Heterogeneity in Computational Benefits}

Although overall forecasting accuracy may saturate at a shallow loop depth, individual locations can continue to respond differently to additional computation. Figure~\ref{fig:atlas} reveals distinct spatial patterns of computational saturation across geographical forecasting tasks. Shallow loop depths dominate the two traffic speed datasets (a,b), particularly PEMS-BAY, where deeper saturation depths appear only along selected road segments. In contrast, London AQ and CAMELS-US (c,f) exhibit a more diverse mixture of loop depths, with shallow and deep saturation occurring at different monitoring locations. Deeper CAMELS gauges form a small group in the southwest of the mapped region, whereas depths are interspersed among the London stations.

The spatial organization is particularly evident in NYC Taxi and ERA5. In New York, depth three dominates Staten Island (panel d), whereas a more heterogeneous mixture of depths occurs across other parts of the city. On the ERA5 grid (panel e), depth one dominates the interior, while deeper saturation depths are concentrated along parts of the western and southern boundaries. 

Figure~\ref{fig:cluster} compares the depth of saturation with the size of the gain. On ERA5, some western and southern cells stand out on both the depth map and the absolute-gain map (a,b). Locations with the same CSD can achieve very different accuracy gains.

The spatial mismatch between saturation depth and absolute accuracy gain is particularly evident in New York. All 20 taxi zones on Staten Island reach computational saturation at depth three (Figure~\ref{fig:cluster}e), yet their absolute accuracy gains remain small. In contrast, the largest absolute gains occur in several Manhattan zones, including East Village, Midtown Center, and Upper East Side North (Figure~\ref{fig:cluster}f). Locations with deeper saturation depths do not necessarily achieve larger accuracy gains.

\begin{figure*}[!tp]\centering\includegraphics[width=.95\textwidth]{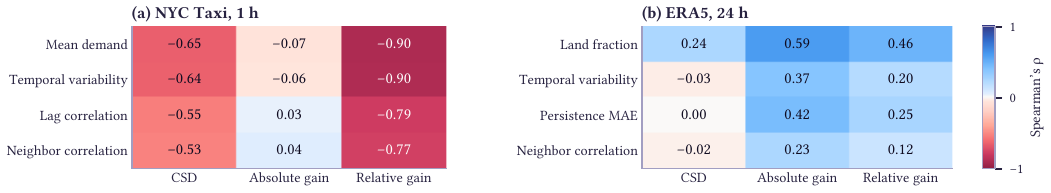}
\caption{Relationships between geographical characteristics and computational benefits. Each cell represents a Spearman rank correlation across locations for Native Tail-Loop at the primary forecast horizon. Positive and negative values indicate positive and negative associations, respectively, while values closer to $\pm1$ indicate stronger monotonic relationships. Values near zero indicate little monotonic association. Absolute and relative gains are evaluated at each location's best loop depth. Figure~\ref{fig:associations} provides the complete correlation results.}\Description{In New York, mean demand correlates with saturation depth and relative gain but weakly with absolute gain. In ERA5, land fraction correlates more strongly with absolute gain than with saturation depth.}\label{fig:geo-selected}\end{figure*}

\begin{figure*}[!tp]\centering\includegraphics[width=.955\textwidth]{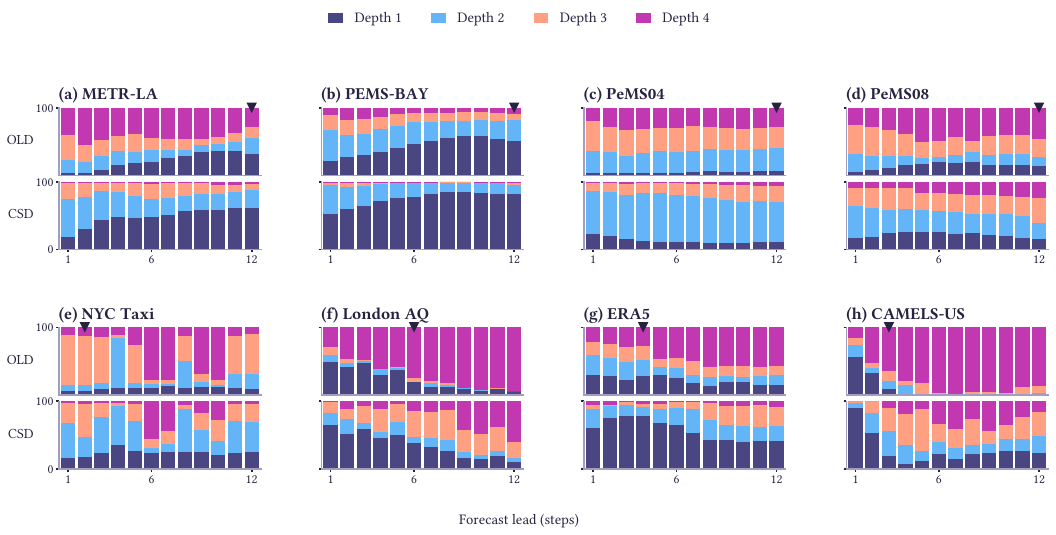}
\caption{Local depth distributions at all twelve horizons for Native Tail-Loop. For each dataset the upper bars give OLD and the lower bars CSD. Each bar totals 100\% of locations with valid MAE at that horizon. Each location counts once. Triangles mark the primary horizons. Figures~\ref{fig:local-NM4}--\ref{fig:local-CM4} show the other configurations separately.}\Description{Eight pairs of stacked bar charts. The mix of local depths varies across horizons. More New York locations first attain near-optimal accuracy at depth four at intermediate leads.}\label{fig:local}\end{figure*}

\begin{figure*}[!tp]\centering
\includegraphics[width=.98\textwidth]{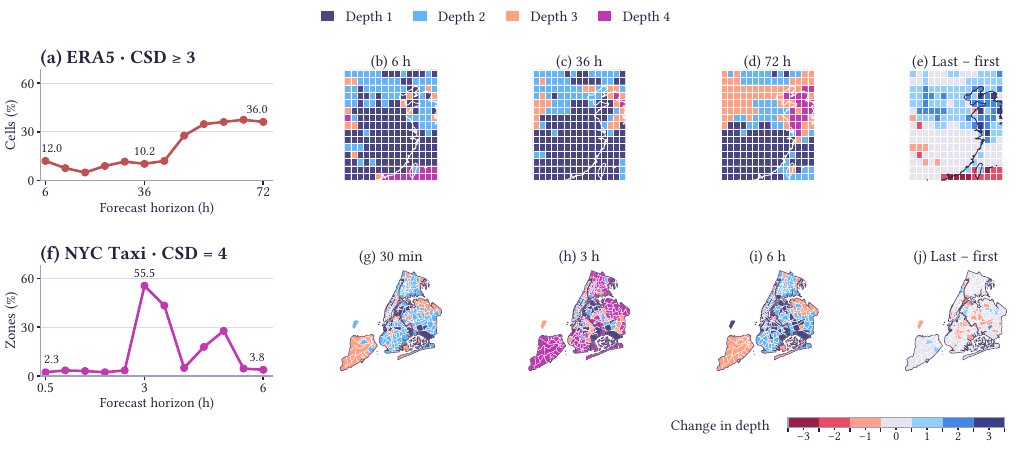}
\par\smallskip{\small\bfseries (k) Regional MAE reduction by loop depth and forecast horizon\par}\includegraphics[width=.89\textwidth]{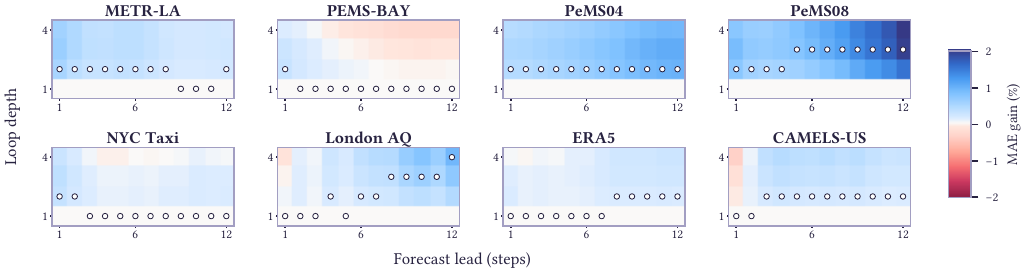}
\caption{Native Tail-Loop across forecast horizons. (a) ERA5 cells at CSD three or four. (f) New York zones at CSD four. Panels (b--d,g--i) map CSD at leads 1, 6 and 12. Panels (e,j) show the endpoint change in depth, with blue for deeper and red for shallower. (k) Regional MAE reduction from depth one on a common scale. Dots identify regional CSD.}
\Description{The New York share peaks at three hours. The ERA5 endpoint difference map shows deepening across northern cells and shallowing in the south. Regional gains increase with horizon on PeMS08.}\label{fig:horizon}\end{figure*}
\begin{figure*}[!tp]\centering\includegraphics[width=.98\textwidth]{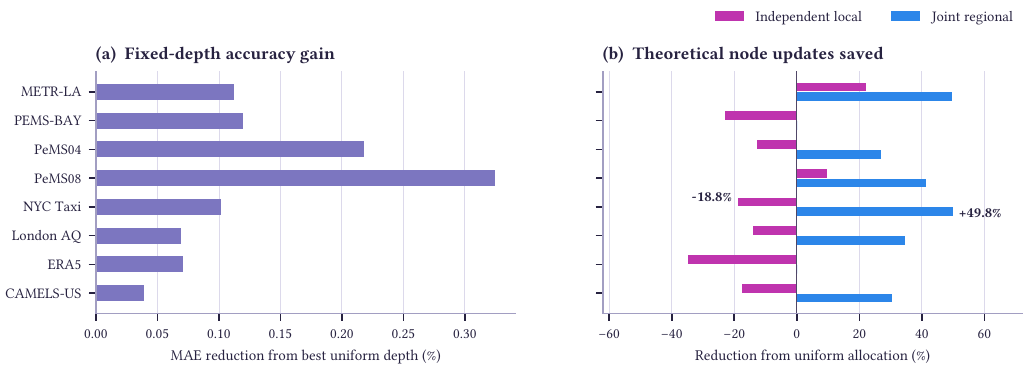}
\caption{Accuracy and computational cost of fixed local depths at the primary lead for Native Tail-Loop. (a) Best local versus best uniform MAE. (b) Recurrent node updates saved relative to the shallowest uniform depth meeting the same regional ceiling. A negative saving means that allocation uses more updates.}\Description{Local accuracy gains are below 0.33 percent in every task. Joint allocation saves 49.8 percent in New York at the specified tolerance.}\label{fig:cost}\end{figure*}
\begin{figure*}[!tp]\centering\includegraphics[width=.98\textwidth]{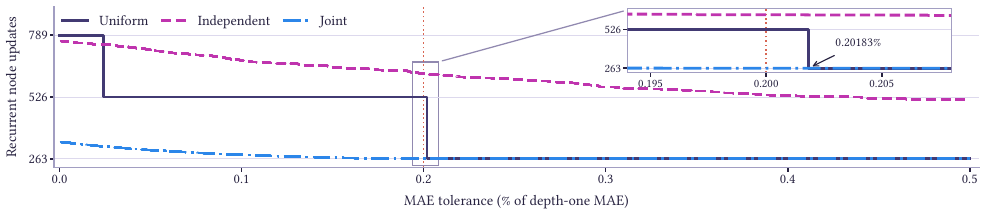}
\caption{Theoretical recurrent node updates for one-hour New York forecasts at different MAE tolerances (Native Tail-Loop, 263 zones). The inset enlarges the switch to uniform depth one at 0.20183\%. The dotted line marks the study tolerance of 0.2\%.}\Description{At 0.1 percent the uniform, independent and joint counts are 526, 681 and 280. At 0.2 percent they are 526, 625 and 264. At 0.5 percent they are 263, 515 and 263.}\label{fig:tolerance-response}\end{figure*}

Staten Island stands out again on the relative-gain map (Figure~\ref{fig:cluster}g). Large relative improvements may result from small initial prediction errors. Across the city, the 66 zones in the lowest demand quartile average a 13.4\% relative gain and an absolute gain of just 0.001845 pickups.

Additional computation improves forecasting accuracy in some areas but increases prediction errors in others (Figure~\ref{fig:cluster}d,h). On ERA5, positive gains are concentrated in parts of the western region, whereas negative gains occur across several central and eastern areas. These opposing changes largely offset each other, with contributions of $+0.00157$ and $-0.00128$ K to regional MAE reduction. The net gain is only 0.00029 K. In New York, most zones show little change in pickup units, while a few zones stand out in each direction. Consequently, a nearly constant regional forecasting error can conceal geographically heterogeneous responses to additional computation.

\begin{table}[!t]\centering\small
\caption{Excess neighbor agreement at the primary forecast horizon. Observed and permutation-mean agreement are percentages. Excess is their difference in percentage points. All eight upper-tail tests give adjusted $p=0.008$.}\label{tab:spatial-tests}
\begin{tabular}{@{}lrrrrrr@{}}\toprule
&\multicolumn{3}{c}{ERA5}&\multicolumn{3}{c}{NYC Taxi}\\
\cmidrule(lr){2-4}\cmidrule(l){5-7}
 & Obs. & Null & Excess & Obs. & Null & Excess\\\midrule
\tableinput tables/spatial-tests.tex
\bottomrule\end{tabular}\end{table}
\begin{table*}[!tp]\centering\small
\caption{Parameter efficiency and inference cost. MAE is the five-seed mean at the primary horizon for models trained from scratch. The looped models use fixed depth four (six spatial block executions). Table~\ref{tab:horizon-scores} uses calibration-selected exits. Parameter savings compare against the six-block untied model. FLOP ratios use three-block Vanilla. Latencies are median milliseconds per batch of 16 on a V100S.}
\label{tab:cost}\begin{tabular}{@{}llrrrrrrrr@{}}\toprule
Dataset & Model & Blocks & Params (M) & Saving & MAE & GFLOPs/origin & Ratio & Single exit (ms) & All exits (ms)\\\midrule
\tableinput tables/cost.tex
\bottomrule\end{tabular}\end{table*}

\paragraph{Spatial clustering and stability.} Computational saturation depths exhibit significant spatial clustering in both ERA5 and NYC Taxi across all four loop configurations (Table~\ref{tab:spatial-tests}). Excess neighborhood agreement reaches up to 24.3 and 26.9 percentage points on ERA5 and NYC Taxi, respectively.

Spatial clustering remains evident when the model is retrained with different random seeds. However, individual locations may shift to different saturation depths. In New York, independently trained models assign the same CSD to only 26.6\% of locations on average (Table~\ref{tab:stability}). Thus, spatial clustering is a recurring phenomenon, even though the saturation depth of an individual location is not necessarily fixed.

\paragraph{Relationships with geographical characteristics.} Figure~\ref{fig:geo-selected} reveals contrasting relationships between geographical characteristics and computational benefits in NYC Taxi and ERA5. In New York, zones with lower taxi demand and lower temporal variability generally reach computational saturation at greater loop depths. Mean taxi demand is strongly negatively correlated with relative accuracy gain ($-$0.90), but has little correlation with absolute gain ($-$0.07). This difference is consistent with the contrasting spatial patterns of absolute and relative gains observed on Staten Island in Figure~\ref{fig:cluster}.

On ERA5, land fraction is positively correlated with absolute accuracy gain (0.59), while its association with saturation depth is weaker. Temporal variability also shows a stronger association with absolute gain (0.37) than with saturation depth ($-0.03$). These contrasting geographical relationships highlight the importance of distinguishing where deeper computation is beneficial from where it produces the largest accuracy improvements.

\subsection{Horizon Dependence of Computational Saturation}

The benefits of additional computation exhibit distinct responses to forecast horizon across forecasting tasks. As shown in Figure~\ref{fig:horizon}k, PeMS08 and London AQ generally benefit more from deeper computation at longer horizons, whereas PEMS-BAY exhibits limited or negative gains. PeMS04 stays at regional depth two throughout, while METR-LA shifts to depth one at some longer leads. These contrasting patterns indicate that longer forecast horizons do not necessarily require greater loop depths.

Figure~\ref{fig:local} highlights substantial differences between the depth that minimizes forecasting error and the depth that achieves near-optimal accuracy. This difference is particularly pronounced in London AQ and CAMELS-US, where many locations achieve their lowest errors at depth four but reach near-optimal accuracy at much shallower depths. Selecting the error-minimizing depth alone can therefore lead to unnecessary computation.

The forecast horizon changes both the proportion and spatial distribution of locations with deeper saturation depths (Figure~\ref{fig:horizon}a--j). On ERA5, the share of cells at CSD three or four rises from 10.2\% at 36 hours to 36.0\% at 72 hours. The maps locate much of this change in the north and east, while some southern cells shift to shallower depths. In New York, the share at depth four rises from 2.3\% at 30 minutes to 55.5\% at three hours, then falls to 3.8\% at six hours. All 20 Staten Island zones reach depth four at three hours and return to three at six hours. Comparing the endpoint maps alone would miss the intermediate peak.

When all twelve horizons are evaluated on the same forecast origins, almost all locations retain the same direction of change in CSD from the first to the last horizon (Table~\ref{tab:check}).

\subsection{Accuracy--Computation Trade-offs}

\paragraph{Accuracy at the best local depths.} Selecting the best fixed depth for each location reduces MAE by less than 0.33\% across all eight datasets (Figure~\ref{fig:cost}a). The reduction in regional MAE over the best uniform depth ranges from 0.039\% on CAMELS-US to 0.324\% on PeMS08 for Native Tail-Loop. Here the test-period errors select one depth per location, held fixed across forecast origins.

\paragraph{Potential computational savings.} Spatially adaptive depth allocation offers much greater potential for computational savings than for improving forecasting accuracy (Figure~\ref{fig:cost}b). At the primary horizons and 0.2\% MAE tolerance, joint depth allocation reduces theoretical recurrent node updates in 15 of the 32 configurations, with savings reaching 56.5\% for Converted Mid-Loop on CAMELS-US (Table~\ref{tab:allocation-all}). All four configurations on PeMS08 achieve savings above 40\%, while those on CAMELS-US achieve savings above 30\%.

The benefits of joint allocation are particularly evident in New York taxi forecasting. For the one-hour Native Tail-Loop forecast, uniform and independent local allocation require 526 and 625 recurrent node updates, respectively, whereas joint allocation requires only 264. This represents a 49.8\% reduction compared with uniform depth allocation at the same regional MAE limit.

Figure~\ref{fig:tolerance-response} further demonstrates that computational savings depend on the required forecasting accuracy. In New York, joint allocation reduces recurrent node updates by 46.8\% and 49.8\% at MAE tolerances of 0.1\% and 0.2\%, respectively. The advantage disappears once uniform depth one satisfies the accuracy requirement. Spatially adaptive computation is therefore most valuable when additional computation is necessary but its predictive benefits vary across locations.

\paragraph{Parameter efficiency and inference cost.} Weight sharing substantially improves parameter efficiency. At the same spatial computational depth, both loop architectures require approximately 30\% fewer parameters than the untied Transformer (Table~\ref{tab:cost}). Tail-Loop also achieves approximately 24\% lower inference latency than Mid-Loop when generating forecasts at all four loop depths, making it particularly attractive for multi-depth forecasting. Increasing the executed spatial depth nevertheless increases computational cost relative to three-block Vanilla. In Mid-Loop, each forecast also executes the final spatial block. At fixed depth four, Mid-Loop gives the lowest mean MAE on PeMS08, while the untied model gives the lowest on ERA5.

\section{Discussion}
\paragraph{A computational dimension of spatial heterogeneity.} Existing geo\-spatial forecasting models primarily address spatial heterogeneity by learning location-specific representations, spatial dependencies, and model parameters. Our findings reveal an additional dimension --- different geographical locations benefit from different computational depths. Although overall forecasting accuracy often saturates early, additional computation can improve predictions in some areas while worsening them in others. Moreover, the locations with deeper saturation depths do not necessarily achieve the largest accuracy gains. These findings suggest that evaluating computational depth requires considering both the spatial distribution and the magnitude of predictive benefits.

\paragraph{Location- and horizon-aware computation.} The spatial clustering of saturation depths indicates that geographical information may help guide computational allocation. However, the appropriate loop depth for an individual location can change across model fits and forecast horizons. A fixed computational depth assigned solely according to geographical location may therefore be insufficient. Future forecasting models could jointly consider location characteristics, forecast horizons, and current observations to determine whether additional computation is beneficial.

\paragraph{Computational efficiency and accuracy requirements.} Our results suggest that spatially adaptive computation may offer greater opportunities for computational savings than for improving forecasting accuracy. Its potential depends on the accuracy requirements of the application. A regional accuracy target allows computational resources to be allocated preferentially to locations where additional computation provides greater benefits, whereas location-specific accuracy requirements may require a different allocation. Spatially adaptive forecasting should therefore consider both predictive benefits and application-specific accuracy requirements.

\paragraph{Limitations and future work.} This study examines recurrent spatial computation using one forecasting backbone and two loop architectures. The ERA5 study boundary may influence the pattern at the grid perimeter. Future work should extend the analysis to different forecasting architectures, spatial resolutions, and geographical domains. Of particular interest is the development of spatially adaptive execution mechanisms that can translate location-specific computational depths into actual computational savings while accounting for spatial dependencies and shared representations across forecast horizons.

\section{Conclusion}
This study investigates spatial heterogeneity in the benefits of additional computation using looped Transformers for geospatial forecasting. Experiments across eight datasets reveal three major findings. First, computational benefits generally saturate early, with 25 of 32 configurations reaching near-optimal overall forecasting accuracy at a loop depth of two or less at their primary horizons. Second, computational benefits exhibit spatial heterogeneity, significant spatial clustering in both geographical case studies, and non-monotonic variations with forecast horizon. Third, although fixed location-specific depths offer limited additional accuracy, spatially adaptive depth allocation can substantially reduce theoretical computational requirements under appropriate accuracy constraints, with nearly 50\% fewer recurrent node updates than uniform depth in one-hour New York taxi forecasting at the same regional accuracy requirement. These findings reveal a computational dimension of spatial heterogeneity and provide an empirical foundation for developing spatially adaptive geospatial forecasting models.

\FloatBarrier
\section*{Code and Data Availability}
Model code, error summaries and scripts to reproduce the main results are available at \url{https://github.com/LouisChenki/ST-LoopNet}. Section~\ref{sec:v9data} lists the original data sources.

\begin{acks}
We used Central South University’s high-performance computing platform.{}
The authors used \mbox{GPT Astra 6.2} responsibly to revise the code and polish the full text. They remain accountable for both.
\end{acks}
\bibliographystyle{ACM-Reference-Format}
\bibliography{references}
\FloatBarrier
\appendix
\setcounter{dbltopnumber}{3}
\section{Supplementary analyses and replication details}\label{sec:audit}
\newcommand{\allocationtable}{%
\begin{table}[!ht]\centering\small
\caption{Theoretical updates saved (\%) at the primary horizon and 0.2\% tolerance. Each pair gives independent / joint savings versus uniform depth. Negative values indicate higher cost. All assignments satisfy the regional MAE ceiling.}\label{tab:allocation-all}
\setlength{\tabcolsep}{2.8pt}\begin{tabular}{@{}lrrrr@{}}\toprule &\multicolumn{2}{c}{Native}&\multicolumn{2}{c}{Converted}\\
\cmidrule(lr){2-3}\cmidrule(l){4-5}Dataset & Tail & Mid & Tail & Mid\\\midrule
\tableinput tables/allocation-all.tex
\bottomrule\end{tabular}\end{table}}
\subsection{Supplementary experimental settings and sensitivity checks}

\begin{figure*}[!t]\centering\includegraphics[width=.94\textwidth]{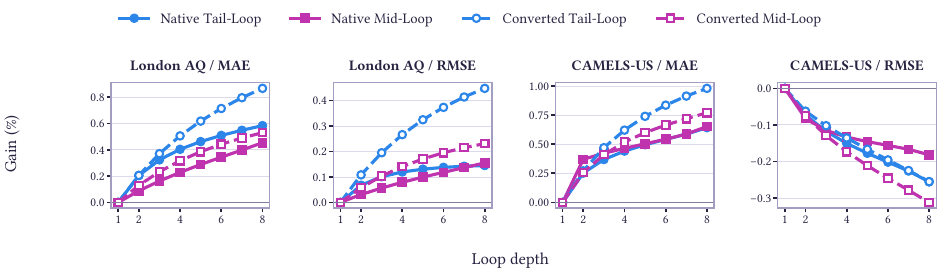}
\caption{Further computation can improve one risk while worsening another. On the four depth-eight CAMELS models, MAE decreases from depth four to eight while RMSE increases. Each panel uses its own vertical scale.}
\Description{Four panels report MAE and RMSE gains relative to depth one for London and CAMELS.}\label{fig:deep}\end{figure*}

\paragraph{Training and evaluation.}
Of the 290 training trajectories, 205 reached their best validation loss after epoch eight. Table~\ref{tab:horizon-scores} averages five test MAEs and five test RMSEs at the calibration-selected exits. At fixed depth, identical masks across seeds make the pooled MAE equal to the mean seed MAE. Averaging seed RMSEs can differ from taking the square root of pooled mean squared error. Equation~\eqref{eq:allocation} uses pooled MAE.

\paragraph{Sensitivity checks.}
With training caps extended by 20 epochs, Converted Tail-Loop improves PeMS08 MAE over Vanilla by 0.119 vehicles on the same test period. At the cost of about 15 Vanilla epochs, Vanilla outperforms exit four in all eight profiled comparisons. Under a common mask, 95.2--100\% of locations retain their direction of endpoint depth change, including ties (Table~\ref{tab:check}). Both geographical cases retain all origins. At 0.2\% tolerance, uniform depth one misses the NYC ceiling by 0.000030 pickups.
\paragraph{Tolerance, units and missingness.}
Table~\ref{tab:tol} varies the MAE tolerance on the same graphs and permutations. At 0.5\% every ERA5 Native Mid-Loop cell has the same CSD. In New York, removing the shortest shared boundary or excluding the six isolated zones from the label pool changes the primary Native Tail-Loop estimate by less than 0.3 pp. Figure~\ref{fig:overview} shows Bay Ridge (TLC 14), East Village (79) and Brooklyn Heights (33), selected for early saturation, continued benefit and deterioration after the best depth. The vertical axis gives excess MAE above the local minimum as a percentage of depth-one MAE.
\begin{table}[!ht]\centering\small
\caption{Excess neighbor agreement (pp) under three relative allowances. One-sided unadjusted permutation $p=0.001$ except for the zero entry ($p=1$).}\label{tab:tol}
\begin{tabular}{@{}lrrr rrr@{}}\toprule
&\multicolumn{3}{c}{ERA5}&\multicolumn{3}{c}{NYC Taxi}\\
Training / loop&0.1\%&0.2\%&0.5\%&0.1\%&0.2\%&0.5\%\\\midrule
\tableinput tables/tolerance.tex
\bottomrule\end{tabular}\end{table}
\paragraph{Common-origin check.}
Table~\ref{tab:check} gives primary-lead persistence MAE in original units. Kept is the share of valid lead-one location--origin pairs observed at all 12 leads. Up and Down give the shares with deeper and shallower endpoint CSD on this common mask. Agree counts matching directions, including ties, relative to the ordinary masks. London has 71 of 72 stations with valid primary-lead targets.
\begin{table}[!ht]
\caption{Last-observation errors at the primary lead and sensitivity of Native Tail-Loop depths to a common set of origins. Percentages use the definitions in the text.}
\label{tab:check}\centering\small
\begin{tabular}{@{}l@{\enspace}r@{\enspace}r@{\quad}r@{\enspace}r@{\enspace}r@{\enspace}r@{}}
\toprule
&\multicolumn{2}{c}{Persistence}&\multicolumn{4}{c}{Matched origins (\%)}\\
Dataset&MAE&RMSE&Kept&Up&Down&Agree\\\midrule
\tableinput tables/check.tex
\bottomrule\end{tabular}
\end{table}

\paragraph{Fits at maximum loop depth eight.}
Figure~\ref{fig:deep} compares exits of the same depth-eight fit. The fits at maximum depth four in Figure~\ref{fig:gains} have different trained weights.
\begin{table}[ht]\centering\small
\caption{Shared model and training settings. The depth-eight fits are separate experiments on London and CAMELS.}\label{tab:hyper}
\begin{tabular}{@{}lr@{}}\toprule
Configuration & Value\\\midrule
History / forecast length & 12 / 12\\
Temporal / spatial blocks (Vanilla) & 3 / 3\\
Heads / head width / hidden width & 4 / 38 / 152\\
Input / time slot / weekday embeddings & 24 / 24 / 24\\
Adaptive embedding width & 80\\
Feed-forward width / activation & 256 / ReLU\\
Dropout / effective batch size & 0.1 / 16\\
Maximum loop depth & 4 or 8\\
Gate weight / bias at initialization & 0 / $-3$\\\bottomrule
\end{tabular}\end{table}
\begin{table}[ht]\centering\small
\caption{Fixed-depth test MAE / RMSE for Native Tail-Loop on the two geographical case studies. Each row forces the indicated depth for all five fits. The companion gives all 1,536 dataset--configuration--depth--horizon combinations.}\label{tab:fixed}
\begin{tabular}{@{}lrr@{}}\toprule
Depth & NYC Taxi (1 h) & ERA5 (24 h)\\\midrule
\tableinput tables/fixed-examples.tex
\bottomrule\end{tabular}\end{table}
\begin{figure}[!ht]\centering\includegraphics[width=.90\columnwidth]{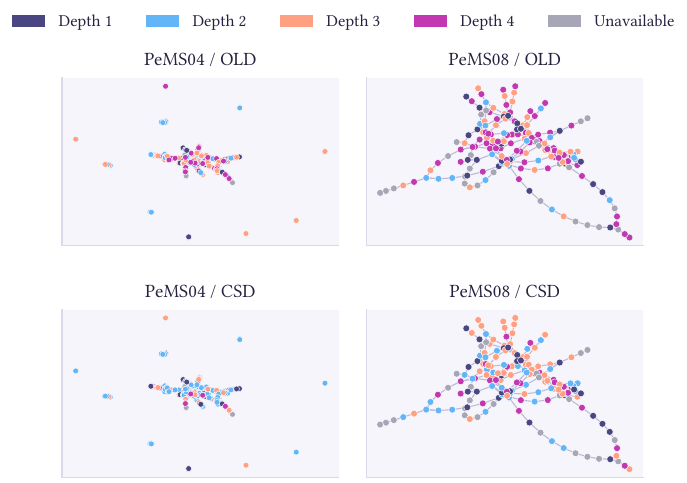}
\caption{PeMS flow channels have known connectivity but incomplete geographical identification. Gray marks 20 ambiguous channels in district 04 and 25 in district 08. The layout has no geographic bearings.}
\Description{Two network layouts with optimal and saturation depths, including ambiguous channels in gray.}\label{fig:topology}\end{figure}

\subsection{Supplementary spatial analyses}\label{sec:moran}
\paragraph{Eligible locations and depth maps.}
At each horizon, a location is eligible if it has at least one valid target. Each eligible location counts once in the depth map, including locations with zero error. When depth-one MAE is zero, we retain the absolute gain, signed gain and depth labels and omit the undefined relative gain. Regional MAE instead weights each location by its share of valid targets.

\paragraph{Random-label test.}
For each primary CSD map, we keep the neighbor graph and depth frequencies fixed and randomly permute the labels over all eligible locations. Isolated locations belong to the label pool and contribute no edges. If $S_h^{(b)}$ denotes the proportion of matching edges in permutation $b$, the one-sided test uses
\[
 p=\frac{1+\sum_{b=1}^{999}\mathbf 1\{S_h^{(b)}\ge S_h\}}{1000}.
\]
Table~\ref{tab:spatial-tests} reports $\min(1,8p)$ for the eight primary comparisons. Table~\ref{tab:tol} reports unadjusted values for the tolerance analysis.

\paragraph{Spatial association of numerical attributes.}
For a numerical variable $x_i$ at location $i$, global Moran's $I$~\cite{moran} measures whether deviations from the mean resemble those of neighboring locations. With $z_i=x_i-\bar{x}$, adjacency weights $\omega_{ij}$, $\omega_{ii}=0$ and $W=\sum_{ij}\omega_{ij}$,
\begin{equation}
 I=\frac{N}{W}\frac{\sum_{ij}\omega_{ij}z_i z_j}{\sum_i z_i^2}.\label{eq:moran}
\end{equation}
Under random reassignment $E[I]=-1/(N-1)$. Values above this expectation indicate that similar values tend to adjoin, and values below it indicate neighboring contrasts. A permutation test assesses significance. A constant field has no defined $I$. The local Moran descriptor~\cite{lisa} multiplies the standardized training mean at a location by the mean standardized value among its neighbors. Local join counts describe clustering around individual locations~\cite{joincount}. Equation~\eqref{eq:joins} measures exact label agreement over the whole graph.

\begin{figure}[!ht]\centering\includegraphics[width=.97\columnwidth]{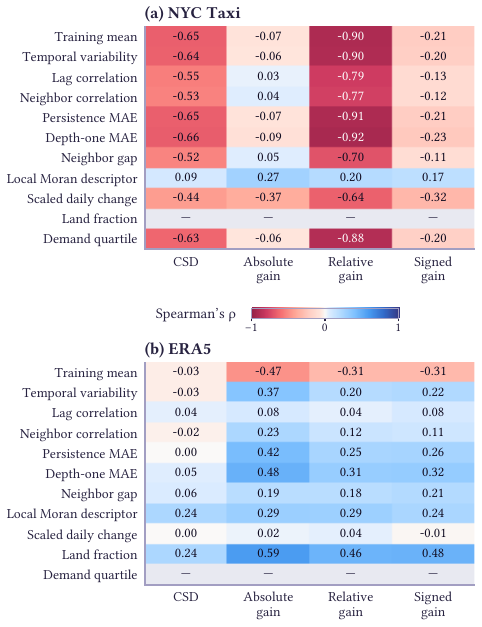}
\caption{Associations of location attributes with local CSD, best absolute or relative gain, and signed gain at depth four. Cells report Spearman correlations for Native Tail-Loop at the primary horizon. Positive and negative values give the direction of monotonic association. Values near $\pm1$ indicate stronger associations, and values near zero indicate weak associations. Gray marks unavailable coefficients. Depth-one MAE uses test forecasts.}\Description{Two correlation matrices distinguish depth from gain for New York and ERA5.}\label{fig:associations}\end{figure}
\begin{figure*}[!tp]\centering\includegraphics[width=.81\textwidth]{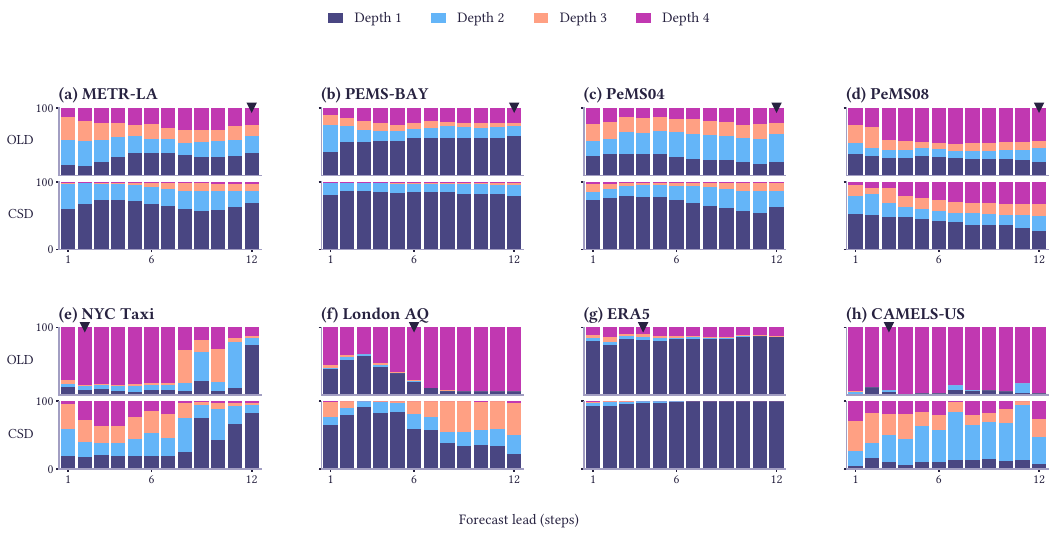}
\caption{Location shares at each OLD (upper bars) and CSD (lower bars) across twelve horizons for Native Mid-Loop. Triangles mark primary horizons. Percentages use eligible locations within each dataset and horizon.}\Description{Paired stacked bars for each of eight datasets, with all four depths and twelve forecast horizons.}\label{fig:local-NM4}\end{figure*}
\begin{figure*}[!tp]\centering\includegraphics[width=.88\textwidth]{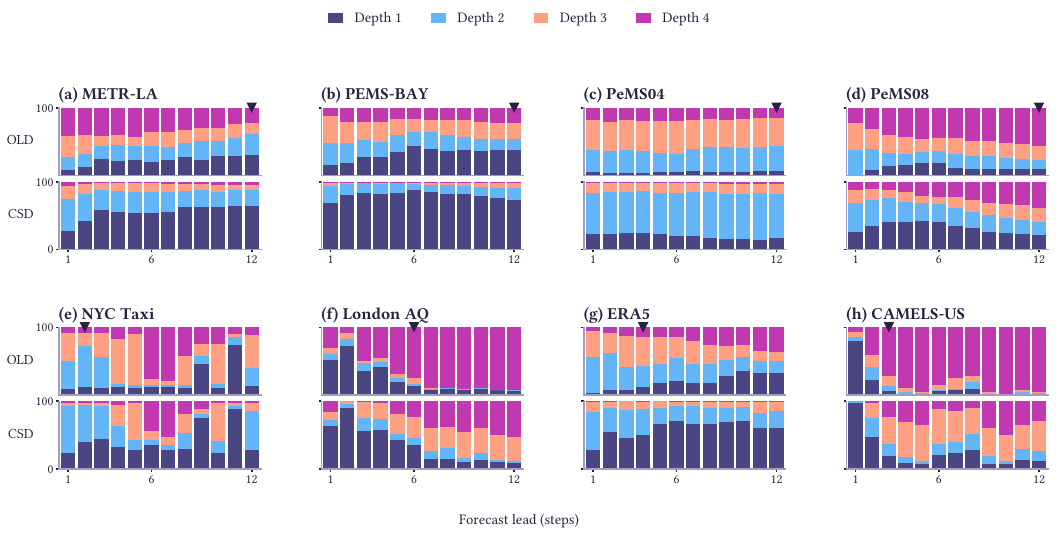}
\caption{Location shares at each OLD (upper bars) and CSD (lower bars) across twelve horizons for Converted Tail-Loop. Triangles mark primary horizons. Percentages use eligible locations within each dataset and horizon.}\Description{Paired stacked bars for each of eight datasets, with all four depths and twelve forecast horizons.}\label{fig:local-CT4}\end{figure*}
\begin{figure*}[!tp]\centering\includegraphics[width=.88\textwidth]{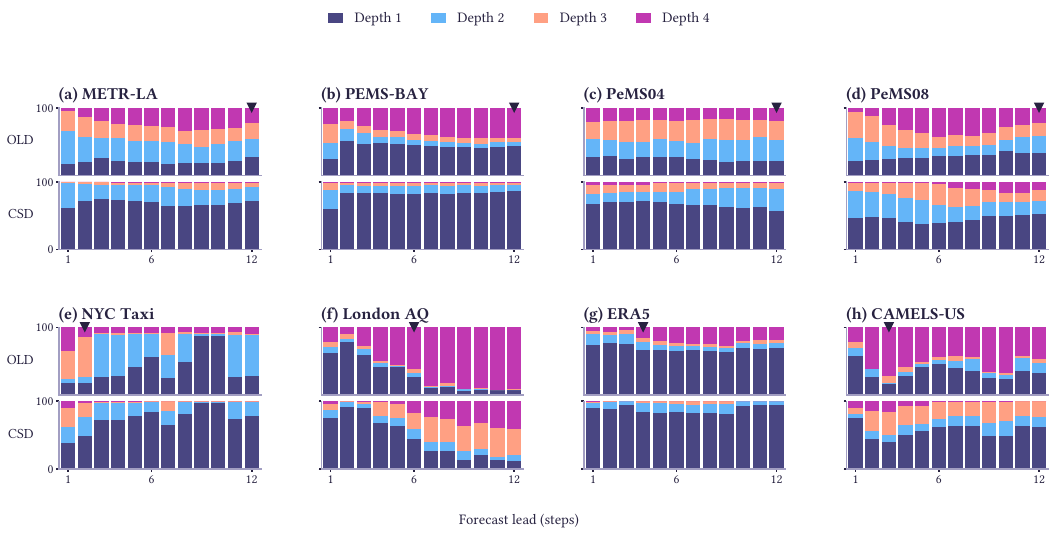}
\caption{Location shares at each OLD (upper bars) and CSD (lower bars) across twelve horizons for Converted Mid-Loop. Triangles mark primary horizons. Percentages use eligible locations within each dataset and horizon.}\Description{Paired stacked bars for each of eight datasets, with all four depths and twelve forecast horizons.}\label{fig:local-CM4}\end{figure*}

\paragraph{Stability of labels and clustering.}
Table~\ref{tab:stability} averages Eq.~\eqref{eq:mapmatch} over ten seed pairs or three period pairs. The expected location match is $\sum_k p_{a,k}p_{b,k}$, where $p_{a,k}$ is the share at depth $k$ in map $a$. Within each repeated map we use exact random-label agreement, $\sum_j n_j(n_j-1)/[N(N-1)]$, in place of the primary tests’ permutation mean. Each seed map covers the whole test period. Each period map pools five fits over disjoint forecast-origin days. ERA5 has 194 days per period (26 May--5 December 2021, 6 December 2021--17 June 2022, 18 June--28 December 2022). NYC has 25, 24 and 24 days (19 October--13 November, 14 November--7 December, 8--31 December 2023).
\begin{table}[!ht]\centering\small
\caption{Native Tail-Loop stability at the primary horizon. All five fits in each region show positive excess neighbor agreement. Location match and expected match are means over ten seed pairs or three period pairs (\%). Excess is the range across maps (pp).}\label{tab:stability}
\begin{tabular}{@{}llrrr@{}}\toprule Region& Maps& Match & Expected & Excess range\\\midrule
ERA5&Five seeds&50.1&45.3&9.9 to 21.7\\
&Three periods&54.1&50.1&14.3 to 27.0\\
NYC Taxi&Five seeds&26.6&19.4&6.9 to 17.5\\
&Three periods&74.3&35.1&16.2 to 22.3\\\bottomrule
\end{tabular}\end{table}

\paragraph{Geographic identities and feature construction.}
We link locations by sensor, station, gauge or zone ID, or by ERA5 grid index. Some PeMS channels have identical observed series and ambiguous identities (gray in Figure~\ref{fig:topology}).

ERA5 land fraction comes from the static land--sea mask of the WeatherBench~2 ERA5 temperature product~\cite{wb2}. We matched the 225 cell centers by latitude and longitude on the original $1.5^\circ$ grid to within $10^{-10}$ degrees. For NYC Taxi, mean demand is the average training-period pickup count per half-hour in each TLC zone.

Temporal variability is the standard deviation of the observed training series. Lag correlation is the Pearson correlation at the primary interval, one hour (two steps) in New York and 24 hours (four steps) on ERA5. Persistence MAE averages absolute differences over the same valid pairs. Scaled daily change averages absolute differences 24 hours apart (48 steps in New York, four on ERA5) and divides by the location’s training standard deviation. The ratio is undefined for a constant series.

Neighbor correlation averages contemporaneous correlations with adjoining locations. Neighbor dissimilarity averages the absolute differences between their training means and the focal mean. Neighbor descriptors use equal weights and are undefined at isolated locations. Depth-one MAE measures difficulty on the test forecasts.

\paragraph{Rank correlations.}
For each pair of variables, we omit locations missing either value, assign tied values their average rank, and compute the Pearson correlation of the two rank vectors. A constant variable has no defined coefficient. Figure~\ref{fig:associations} shows the full set of associations for Native Tail-Loop. The replication package gives the coefficients and pairwise sample sizes.

\subsection{Depth distributions and computational allocation}\label{sec:allocation-details}
Figures~\ref{fig:local-NM4}--\ref{fig:local-CM4} extend Figure~\ref{fig:local} to the other three loop configurations. Table~\ref{tab:allocation-all} reports savings at each primary horizon for all four configurations.

\paragraph{Minimum update count.}
With one execution already counted at each location, let $F_i(b)$ be the lowest absolute-error sum for the first $i$ locations using $b$ additional executions. Start with $F_0(0)=0$ and assign infinite cost to infeasible states. Adding a location gives
\[
 F_i(b)=\min_{1\le k\le K_{\max}}\bigl\{F_{i-1}(b-k+1)+n_{i,h}R_{i,h}(k)\bigr\}.
\]
The smallest $b$ satisfying $F_N(b)/\sum_i n_{i,h}\le B_h$ gives the optimal total of $N+b$ recurrent node updates.
The budget counts shared-block executions. Table~\ref{tab:cost} times the full dense model, including the temporal encoder, other spatial blocks, gates and head. All twelve forecast horizons share the hidden states produced at each depth. Each budget is optimized for one horizon. A full-forecast budget would count executions shared across horizons once.
\allocationtable

\end{document}